\RequirePackage[T1]{fontenc}
\documentclass[letterpaper,10pt,conference]{ieeeconf}
\IEEEoverridecommandlockouts
\usepackage{graphicx}
\usepackage{flafter}
\usepackage{amsmath,amssymb}
\usepackage{multirow}
\usepackage{booktabs}
\usepackage{url}
\newcommand{\paperfigure}[2][]{\includegraphics[#1]{#2}}
\newcommand{\RV}{\operatorname{RV}}
\newcommand{\InvRV}{\operatorname{InvRV}}
\newcommand{\SRV}{\operatorname{SRV}}
\newcommand{\Reach}{\mathcal B_{\mathrm{reach}}}
\title{\LARGE\bf
EnRoute3D: Active 3D Exploration in Occluded Spaces with Mobile Manipulators}

\author{
\authorblockN{
Jiamei Ren\textsuperscript{1},
Zihao Mao\textsuperscript{1},
Peng Qiu\textsuperscript{1},
Chao Wang\textsuperscript{2,*},
Wenjie Song\textsuperscript{1,*}
}
}

\begin{document}
\bstctlcite{IEEEcontrol}
\maketitle

\begingroup
\renewcommand{\thefootnote}{}
\footnotetext{
\textsuperscript{1} Beijing Institute of Technology,
Beijing, China.
\textsuperscript{2} Qiyuan Lab, Beijing, China.

\textsuperscript{*} Corresponding authors:
Chao Wang (wangchao1@qiyuanlab.com);
Wenjie Song (songwj@bit.edu.cn).
}
\endgroup

\thispagestyle{empty}
\pagestyle{empty}

\begin{abstract}
Mobile manipulators equipped with articulated wrist cameras enable flexible observation of narrow recesses and occluded interiors beyond the view of chassis-mounted sensors. However, coordinating observations across multiple blind spots requires satisfying coupled visibility, reachability, and collision constraints. To address these challenges, we present EnRoute3D, a route-guided framework that extends active 3D exploration into blind spots. By jointly considering visibility and geometric reachability, we identify informative viewpoints and their candidate base supports to construct active perception tasks. These tasks are organized along a reference route to coordinate blind-spot sensing with base travel. To achieve more complete coverage of occluded regions, continuous observation windows select complementary viewpoints based on incremental coverage and coordinate their execution through feasible whole-body trajectories. Simulation experiments demonstrate faster exploration and more complete blind-spot coverage than a sensor-matched baseline, while real-world experiments further illustrate progressive exploration of occluded indoor regions.
\end{abstract}

\section{Introduction}
\label{sec:introduction}
\begin{figure}[!t]
    \centering
    \paperfigure[width=0.9\columnwidth]{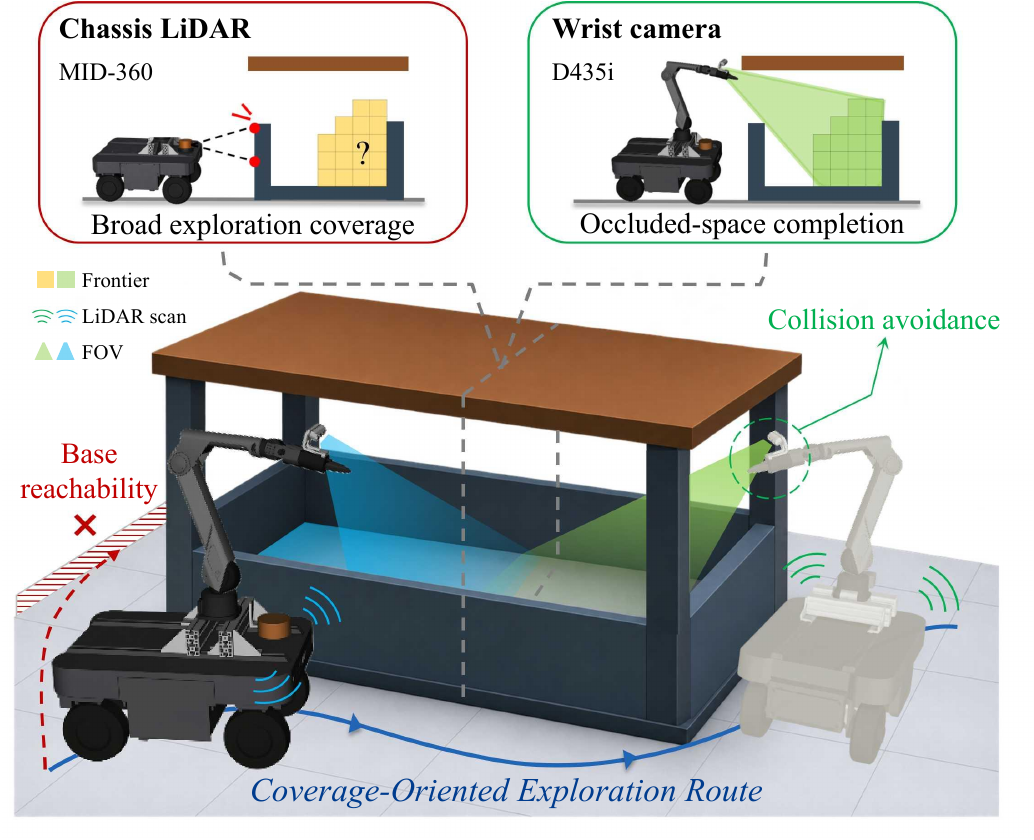}
    \caption{EnRoute3D coordinates chassis LiDAR and wrist-camera sensing for active 3D exploration, improving overall coverage while satisfying visibility, base-reachability, and collision-avoidance constraints.}
    \label{fig:exploration_demo}
\end{figure}

Autonomous exploration supports indoor inspection,
warehouse monitoring, and mapping by coordinating
robot sensing and motion to reveal unknown
space~\cite{613851,Cao-RSS-21}.
Unmanned ground vehicles (UGVs)
equipped with LiDAR efficiently map surroundings during
navigation, yet narrow recesses and occluded
interiors may remain unobserved due to limited
lines of sight, limiting map completeness 
and spatial information for subsequent tasks. 
Mobile manipulators equipped with heterogeneous
sensors offer a solution: a chassis-mounted LiDAR
provides broad environmental perception, while
a wrist-mounted RGB-D camera leverages arm mobility
to observe occluded spaces from flexible viewpoints
(Fig.~\ref{fig:exploration_demo}).
Despite advances in mobile exploration and
inspection~\cite{9695293}, effectively
exploiting articulated sensing in unknown,
cluttered environments remains challenging.

\begin{figure*}[!t]
    \centering
    \paperfigure[width=0.94\textwidth]
    {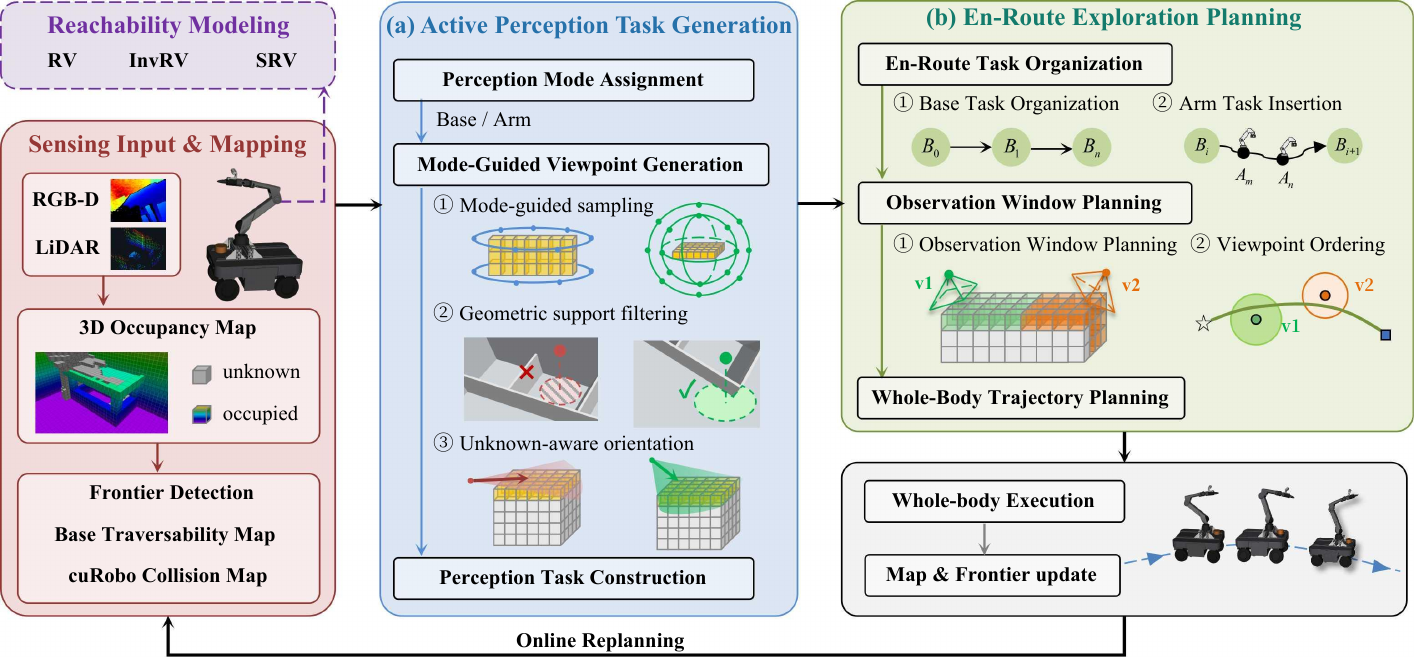}
    \caption{Overview of the proposed EnRoute3D framework for active blind-spot exploration. Active perception tasks are constructed from the updated map by pairing informative viewpoints with candidate base supports. Route-guided planning organizes these tasks into observation windows and whole-body trajectories, while measurements acquired during execution drive map updates and online replanning.}
    \label{fig:overview_double}
\end{figure*}

Effective blind-spot exploration requires
viewpoints that are both informative and
physically realizable.
Narrow openings restrict useful
camera viewpoints, while nearby obstacles constrain
the base positions and arm configurations
needed to realize them.
Even a feasible viewpoint may reveal only part
of an occluded region, requiring further observations.
When planning multiple exploration tasks,
viewpoint choices also affect base travel
between observations.
A camera viewpoint may admit
multiple base supports, while a single base
position may support several views. 
This many-to-many
relationship couples viewpoint selection,
base placement, and task ordering.
Effective
blind-spot exploration thus requires coordinating
informative sensing, feasible base--arm motion,
and exploration decisions to reveal occluded
unknown space while limiting time and motion cost.

To address these challenges, we present EnRoute3D,
a route-guided hierarchical framework for active
blind-spot exploration. The key insight is that
base travel not only connects exploration tasks
but also creates opportunities for articulated
sensing, while local blind-spot exploration
benefits from continuous rather than
isolated observations.
EnRoute3D distinguishes
Base tasks targeting readily observable frontiers
from Arm tasks addressing occluded regions
requiring articulated sensing.
Mode-guided sampling
generates informative viewpoints, while geometric
reachability retains multiple viewpoint-support
alternatives.
Base tasks establish a reference route for
global exploration. 
Swept reachable volumes identify route-supported Arm observations,
while support distances guide assignments when route overlap is absent.
Local planning then determines feasible whole-body
motion. 
For Arm tasks, adaptive observation
windows further organize complementary views
into continuous whole-body motion to reveal
occluded space. 

The main contributions of this work are:
\begin{itemize}
    \item \textbf{Active perception task generation.}
    We introduce mode-guided task generation that
    distinguishes readily observable frontiers from
    regions requiring articulated sensing. Joint
    frontier and unknown-space visibility, combined
    with geometric reachability, yields informative
    tasks with multiple viewpoint-support alternatives.

    \item \textbf{Continuous observation windows.}
    We develop adaptive observation windows for Arm
    tasks, selecting complementary viewpoints 
    according to incremental coverage. 
    Feasible whole-body configurations are
    connected through continuous trajectories for
    local blind-spot exploration.

    \item \textbf{A route-guided hierarchical exploration framework.}
    We develop a lightweight hierarchy that schedules
    Arm tasks along a Base-task reference route while
    preserving multiple viewpoint-support alternatives.
    Whole-body configuration selection and motion 
    planning are deferred to the local stage.
\end{itemize}

\section{Related Work}
\label{sec:related_work}

\subsection{Frontier-Based Autonomous 3D Exploration}
Frontiers are defined as the boundary between
known free and unknown space and serve as candidate
goals for autonomous exploration~\cite{613851}.
FUEL maintains incremental frontiers and plans
hierarchical tours~\cite{9324988}, while TARE
combines local coverage with coarse global
planning~\cite{Cao-RSS-21}.
FAEL streamlines environment preprocessing and
path optimization~\cite{10015689}, and FALCON
guides exploration through coverage
paths~\cite{10816079}.
EPIC constructs observation and topological
representations from point clouds~\cite{10945408},
whereas SC-Explorer incorporates scene completion
to inform exploration
decisions~\cite{schmid2022scexplorerincremental3dscene}.
Extending exploration to mobile manipulators
requires jointly considering where to observe
and how to position the base and arm to access
informative views of occluded regions.

\subsection{Active View Planning for Mobile Manipulators}
Receding-horizon NBV considers view sequences
for 3D exploration~\cite{7487281};
SEE uses measurement density and occlusion
reasoning for surface
coverage~\cite{doi:10.1177/02783649241230098}.
Naazare \emph{et al.} combine exploration
and inspection through weighted information
gain~\cite{9695293}. Multiple-view
shape completion supports grasp
planning~\cite{9981277},
while ActPerMoMa evaluates path-wise
information gain and grasp
reachability~\cite{10610714}.
Xie \emph{et al.} couple perception and
manipulation through reachability-constrained
key-state planning~\cite{10610753}.
EnRoute3D focuses on confined blind spots,
combining frontier and unknown-space visibility
assessment with complementary views executed
within continuous observation windows.

\subsection{Coordinated Planning for Mobile Manipulators}
Capability maps describe manipulator
workspaces~\cite{4399105};
reachability inversion~\cite{6630839}
and RM4D~\cite{11128095} support base
placement. Manipulability-aware
placement~\cite{robotics13080122} and base
sequencing for multiple goals~\cite{9196999}
address execution constraints.
Kong \emph{et al.}~\cite{KONG2025102821}
jointly optimize station assignment, viewpoint
selection, and visit order for mobile visual
inspection. Unlike inspection with predefined
coverage targets, EnRoute3D coordinates Base
and Arm observations during online frontier
exploration through route-guided organization,
retaining viewpoint-support alternatives for
local whole-body planning.

\begin{figure}[!t]
\centering
\paperfigure[width=\linewidth]{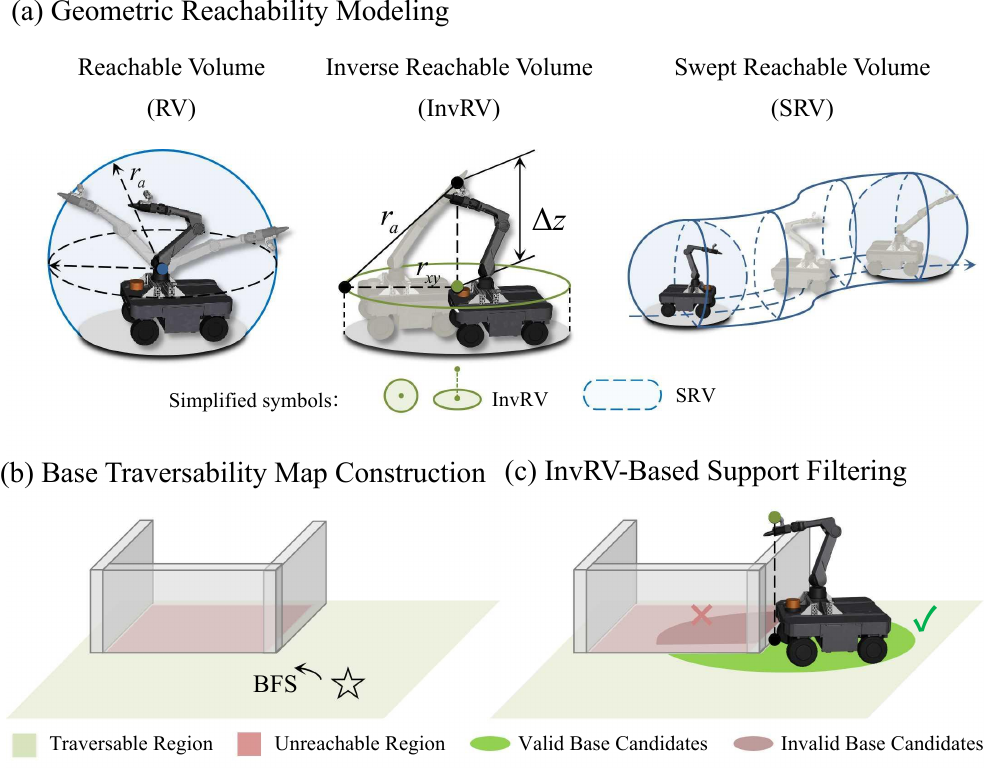}
\caption{Geometric reachability links candidate viewpoints to base supports through RV, InvRV, and SRV. Traversability filtering retains accessible base supports, while whole-body feasibility is verified during local planning.}
\label{fig:reachability}
\label{fig:invrv_support_filtering}
\end{figure}

\section{Problem Formulation and Framework}
\label{sec:problem_framework}

Let $\mathbf q_b=(x_b,y_b,\theta_b)\in SE(2)$ denote the base pose
and $\mathbf q_a\in\mathbb R^n$ the arm configuration, with whole-body
configuration $\mathbf q=[\mathbf q_b^\top,\mathbf q_a^\top]^\top$.
Chassis LiDAR and wrist RGB-D measurements update the occupancy map
$\mathcal M_t=\mathcal M_t^{\mathrm{free}}\cup
\mathcal M_t^{\mathrm{occ}}\cup\mathcal M_t^{\mathrm{unk}}$,
comprising free, occupied, and unknown voxels~\cite{Hornung2013}.
Free voxels adjacent to unknown space form frontier clusters
$\mathcal F_t=\{F_i\}$~\cite{613851,9324988}.
Exploration seeks collision-free, kinematically feasible motion to reveal
unknown regions, including occluded interiors, while limiting time,
base travel, and arm motion.

EnRoute3D constructs perception tasks from informative viewpoints and
candidate base supports, then organizes them along a reference route
(Fig.~\ref{fig:overview_double}).
Local planning selects feasible configurations and complementary views
for Arm-task observation windows, orders configurations, and generates
continuous whole-body trajectories.
Execution measurements update the map and tasks for replanning.

\section{Active Perception Task Generation}
\label{sec:task_generation}
\subsection{Reachability Modeling}
\label{subsec:reachability}

A wrist camera viewpoint is
$\mathbf v=(\mathbf p_v,\mathbf R_v)\in SE(3)$.
Let $\mathbf p_m(\mathbf q_b)=(x_m,y_m,z_m)$ denote the
arm mounting position and $r_a$
the effective camera reach.  We approximate its positional workspace
by a spherical reachable volume (RV)
(Fig.~\ref{fig:reachability}):
\begin{equation}
\RV(\mathbf q_b)=\left\{\mathbf p\in\mathbb R^3:\;
\|\mathbf p-\mathbf p_m(\mathbf q_b)\|_2\le r_a\right\}.
\label{eq:rv}
\end{equation}
For planar motion at fixed mounting height $z_m$, a camera position at
height $z_v$ has a horizontal reach
$r_{xy}=\sqrt{r_a^2-(z_v-z_m)^2}$ when $|z_v-z_m|\le r_a$.
Indexing planar supports by the mounting-point projection
$\mathbf b=(x_m,y_m)$, the inverse reachable region is
\begin{equation}
\InvRV^{xy}(\mathbf p_v)=
\left\{\mathbf b\in\mathbb R^2:
\|\mathbf b-\mathbf p_v^{xy}\|_2\le r_{xy}\right\}.
\label{eq:invrv_disk}
\end{equation}
RV and InvRV provide geometric screening for viewpoint and support selection;
local IK subsequently checks the kinematic feasibility
of candidate viewpoints.

\subsection{Perception Mode Assignment}
\label{subsec:opportunity_discovery}
The complementary capabilities of chassis LiDAR and the articulated
wrist camera motivate two perception modes, $m_i\in\{\mathrm{Base},\mathrm{Arm}\}$, for each
frontier cluster $F_i$.
Base mode targets well-exposed frontiers, whereas Arm mode targets frontiers poorly observed by chassis sensors.
To assess chassis-level observability, ray casting from reachable base
samples estimates visible frontier fractions:
\begin{equation}
S_{\mathrm{obs}}(F_i)=w_1V_i^{\max}+w_2V_i^{\mathrm{mean}}
+w_3R_i^{\mathrm{high}},
\label{eq:mode_score}
\end{equation}
where $V_i^{\max}$ and $V_i^{\mathrm{mean}}$ are
the maximum and mean visible frontier fractions,
and $R_i^{\mathrm{high}}$ is the fraction of reachable
base samples with at least 45\% frontier visibility.
We use $(w_1,w_2,w_3)=(0.20,0.45,0.35)$.
Accessible frontiers with high observability are assigned to Base mode, while poorly exposed frontiers are assigned to Arm mode.

\subsection{Mode-Guided Viewpoint Generation}
\label{subsec:viewpoint_generation}

Both modes generate candidate wrist camera positions. Base tasks use ring sampling at multiple radii and heights, whereas Arm tasks use spherical sampling at multiple radii.
Candidate camera positions must satisfy sensor range constraints and remain in free space within the map boundaries. Let $\Reach\subset\mathbb R^2$ denote the connected
traversable support region in mounting-point
coordinates. Breadth-first grid expansion~\cite{5219222}
extracts this region after footprint and clearance
filtering. For viewpoint $\mathbf v_{ik}$, the geometric support
region combines reachability and base traversability:
\begin{equation}
\mathcal B_{ik}=\InvRV^{xy}(\mathbf p_{ik})\cap\Reach.
\label{eq:support_region}
\end{equation}
Candidates with empty $\mathcal B_{ik}$ are discarded,
retaining views with support options
for kinematic verification.

To optimize viewing direction in occlusion-rich space, we construct
an unknown-probe set $\mathcal P_i^u$ by expanding
from unknown cells adjacent to $F_i$.
Candidate orientations are sampled around directions
toward the frontier center and the probe centroid.
Ray casting identifies the visible frontier set
$V_f(\mathbf v;F_i)$ and visible probe set
$V_u(\mathbf v;\mathcal P_i^u)$, with normalized
coverages
\begin{equation}
\rho_{ik}^{f}=\frac{|V_f(\mathbf v_{ik};F_i)|}{|F_i|},\qquad
\rho_{ik}^{u}=\frac{|V_u(\mathbf v_{ik};\mathcal P_i^u)|}{|\mathcal P_i^u|}.
\label{eq:coverage_viewpoint}
\end{equation}
The joint score
\begin{equation}
s_{ik}=\rho_{ik}^{\mathrm{joint}}=
\min\bigl(\rho_{ik}^{f},\rho_{ik}^{u}\bigr)
\label{eq:joint_visibility}
\end{equation}
favors viewpoints observing both the frontier boundary and the unknown
region beyond it. Candidates with insufficient frontier visibility are removed; the remainder are ranked by $s_{ik}$
for task construction.

\subsection{Perception Task Construction}
\label{subsec:task_construction}
Each task associates a frontier and its mode with
candidate viewpoints, support regions, and scores:
\begin{equation}
\mathcal T_i=(F_i,m_i,\mathcal K_i),\quad
\mathcal K_i=\bigl\{(\mathbf v_{ik},\mathcal B_{ik},s_{ik})\bigr\}_{k=1}^{N_i}.
\label{eq:task}
\end{equation}
The alternatives expose the many-to-many relation between views and
supports to route organization, while preserving realization alternatives
for local whole-body verification.


\begin{figure}[t]
    \centering
    \paperfigure[width=0.90\linewidth]{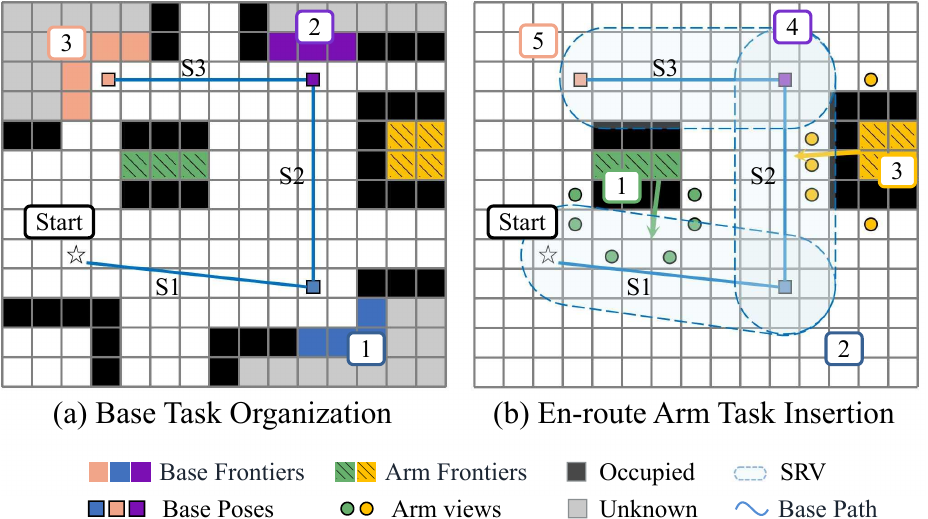}
    \caption{Route-guided task organization.
(a) Representative Base-task supports define a reference route.
(b) Swept reachable volumes guide Arm-task insertion along the route.}
    \label{fig:en_route_planning}
\end{figure}

\begin{figure}[t]
    \centering
    \paperfigure[width=\columnwidth]{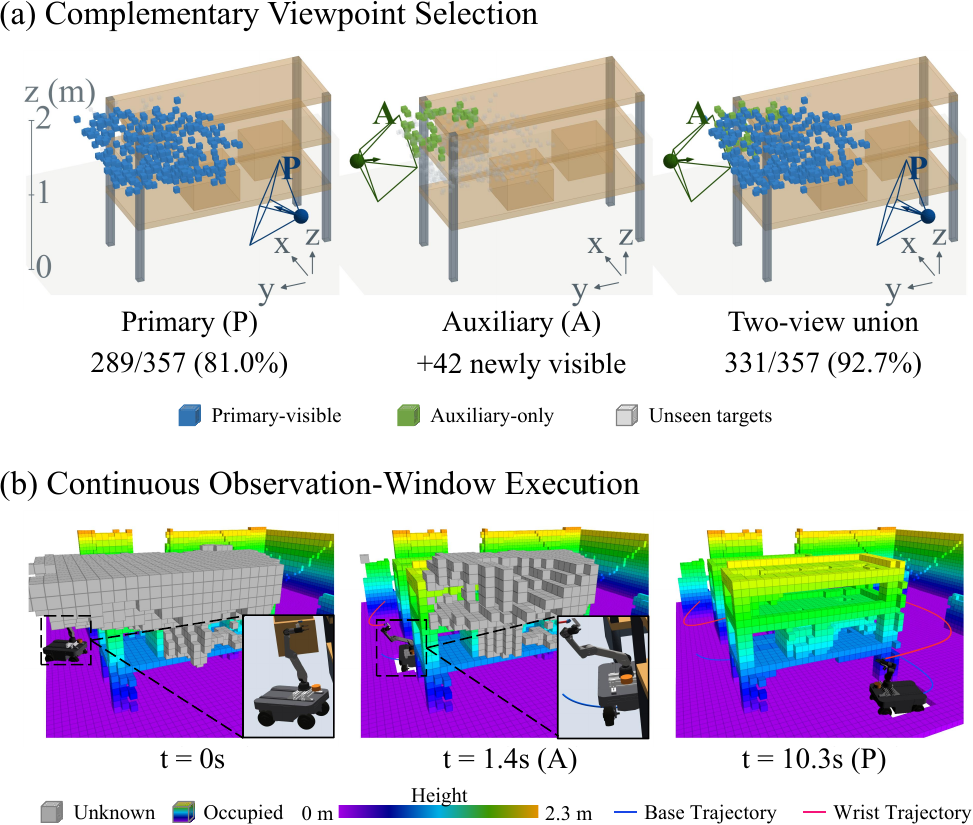}
    \caption{Complementary views reveal targets missed by the primary view. Local configuration sequencing determines the A-to-P order based on motion cost, and execution progressively reveals unknown space.}
    \label{fig:complementary_window_process}
\end{figure}

\section{En-Route Exploration Planning}
\label{sec:planning}

\subsection{Route-Guided Task Organization}
\label{subsec:base_route}

Viewpoint-support alternatives couple
view selection, base travel, and task
ordering. We organize Arm observations along
a Base-task reference route
(Fig.~\ref{fig:en_route_planning}).
This allows local blind-spot observations
to share base travel where possible.

High-scoring Base viewpoints and their
centroid-nearest reachable support
representatives define an asymmetric
traveling salesman problem (ATSP), solved
using LKH~\cite{HELSGAUN2000106} with
footprint-aware travel costs $d_{\mathrm{trav}}$.
The resulting route
$\pi_b:[0,1]\to SE(2)$ comprises segments
$\{\pi_j\}$. Its swept reachable volume is
\begin{equation}
\SRV(\pi_b)=
\bigcup_{s\in[0,1]}\RV(\pi_b(s)).
\label{eq:srv}
\end{equation}
A camera position within the SRV admits
geometric support along the route,
equivalently intersecting its inverse
reachable region.

For Arm task $i$, we weight the overlap
between each viewpoint's support region
and route segment by its visibility score:
\begin{equation}
U_{ij}=\sum_{k=1}^{N_i}s_{ik}
\operatorname{Length}
(\pi_j^{xy}\cap\mathcal B_{ik}),
\label{eq:route_task_score}
\end{equation}
where $\pi_j^{xy}$ is the planar
mounting-point trace. For tasks without
route overlap, we use
$D_{ij}=\sum_k s_{ik}
d_{\mathrm{trav}}(\pi_j^{xy},\mathcal B_{ik})$,
where $d_{\mathrm{trav}}$ between sets
denotes their minimum traversable distance.
Each Arm task is assigned by
\begin{equation}
j_i^\star=
\begin{cases}
\arg\max_j U_{ij}, & \max_j U_{ij}>0,\\
\arg\min_j D_{ij}, & \text{otherwise}.
\end{cases}
\label{eq:arm_task_insertion}
\end{equation}

Arm tasks are ordered by progress along their
associated route segments.
All viewpoint-support alternatives remain
available for local IK and observation-window
planning. When only Arm tasks remain, their
support representatives define the route.
Only the first scheduled task is executed
before replanning.

\subsection{Continuous Observation Window Planning}
\label{subsec:window}
Both Base and Arm tasks require a feasible primary
wrist-camera observation. 
For Arm tasks, additional
complementary viewpoints are organized into a
continuous observation window to reveal occluded
regions.

\noindent\textbf{Primary observation.}
Up to four high-scoring, spatially diverse
viewpoints and their candidate base supports
are evaluated using batched whole-body IK.
We retain configurations satisfying camera-pose
accuracy, joint limits, and collision constraints:
\begin{equation}
\mathcal{Q}_{ik} =
\{\mathbf{q}\in\mathcal{Q}_{\mathrm{free}}:
e_p\leq\varepsilon_p,\;
e_R\leq\varepsilon_R\}.
\end{equation}
Here $e_p$ and $e_R$ are position and orientation
errors relative to viewpoint $v_{ik}$, and
$\mathcal{Q}_{\mathrm{free}}$ contains collision-free
configurations within joint limits.
The simulation tolerances are
$\varepsilon_p=0.10$~m and
$\varepsilon_R=10^\circ$.
High-quality feasible viewpoints are prioritized,
while base supports are selected considering
travel costs to the observation and onward
to the next task. 
The viewpoint associated with the selected
configuration initializes $\mathcal S_i$
for Arm tasks.

\begin{figure}[t]
    \centering
    \paperfigure[width=\columnwidth]{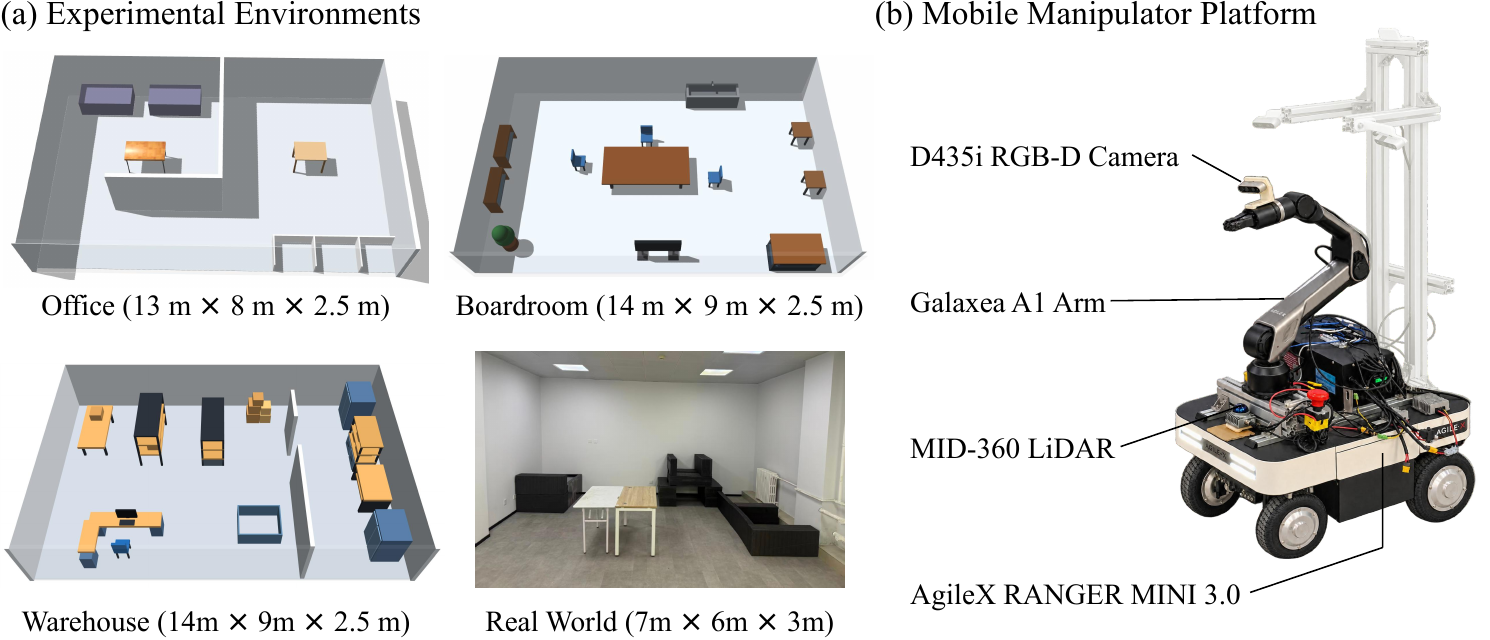}
    \caption{Experimental setup: (a) simulated environments and the real-world environment; (b) mobile manipulator platform.}
    \label{fig:simulation_environments}
\end{figure}

\noindent\textbf{Complementary observations.}
Since a single view may leave parts of a recess
hidden, auxiliary views are selected for their
incremental coverage beyond existing observations.
For $\ell\in\{f,u\}$, the normalized
incremental coverage of a candidate view $\mathbf v$
relative to the selected set $\mathcal S_i$ is
\begin{equation}
\begin{aligned}
U_\ell(\mathcal S_i)
&=\bigcup_{\mathbf v'\in\mathcal S_i}V_\ell(\mathbf v'),\\
\Delta_\ell(\mathbf v\mid\mathcal S_i)
&=\frac{|V_\ell(\mathbf v)\setminus U_\ell(\mathcal S_i)|}
{|D_\ell|}.
\end{aligned}
\label{eq:complementary_visibility}
\end{equation}
where $D_f=F_i$ and $D_u=\mathcal P_i^u$. All sets are evaluated against
the same map snapshot. The complementary-view score is
\begin{equation}
C_{\mathrm{comp}}(\mathbf v\mid\mathcal S_i)
=\tfrac12\Delta_f(\mathbf v\mid\mathcal S_i)
+\tfrac12\Delta_u(\mathbf v\mid\mathcal S_i).
\label{eq:complementarity}
\end{equation}
For each residual region, the highest-scoring
feasible auxiliary view with positive coverage
gain is retained. The number of auxiliary views
thus adapts to the remaining unobserved regions.

\noindent\textbf{Local configuration sequence.}
For each of the $n_i=|\mathcal S_i|$ views,
we select the feasible IK configuration with
the lowest loss before optimizing the visit order.
Let $c_{ab}$ denote the traversable
base connection cost between configurations
$a$ and $b$, accounting for translation and
heading changes, with $c_{ab}=\infty$ for
unavailable connections. Let $h_a^{\mathrm{in}}$
and $h_a^{\mathrm{out}}$ denote the connection
costs from the current state to configuration
$a$ and from $a$ to the next task's representative,
respectively, with $h_a^{\mathrm{out}}=0$
if no successor exists. A permutation
$\eta$ of $\{1,\ldots,n_i\}$ defines the order,
minimizing
\begin{equation}
J(\eta)=h_{\eta(1)}^{\mathrm{in}}
+\sum_{k=1}^{n_i-1}c_{\eta(k),\eta(k+1)}
+h_{\eta(n_i)}^{\mathrm{out}}.
\end{equation}
The primary view guides complementary-view selection,
while the visit order is determined jointly for all
views. The ordered whole-body configurations
$(\mathbf{q}_{i,1},\ldots,\mathbf{q}_{i,n_i})$
constrain the continuous trajectory, with
measurements updating the map during execution
(Fig.~\ref{fig:complementary_window_process}).

\subsection{Whole-Body Trajectory Realization}
\label{subsec:trajectory}
A footprint-aware A* path~\cite{4082128} initializes a piecewise MINCO trajectory
$\boldsymbol\xi(t;P,T)$~\cite{9765821}, with control states $P$
and segment durations $T$. The selected observation configurations impose
hard intermediate and terminal constraints:
\begin{equation}
\begin{aligned}
\boldsymbol\xi(0)&=\mathbf q_{\mathrm{cur}},\quad
\boldsymbol\xi(t_k)=\mathbf q_{i,k},\\
&0<t_1<\cdots<t_{n_i}=T_{\mathrm{end}}.
\end{aligned}
\label{eq:observation_waypoints}
\end{equation}
L-BFGS~\cite{Liu1989} performs collision
optimization followed by time optimization. Observation accuracy,
collisions, and motion limits are checked before execution, with a
primary-view fallback when a multi-view trajectory is unavailable.

\begin{table}[t]
\centering
\caption{Quantitative comparison in the Office and
Boardroom environments.}
\label{tab:benchmark}

\setlength{\tabcolsep}{3pt}
\renewcommand{\arraystretch}{1.12}
\footnotesize

\resizebox{\columnwidth}{!}{%
\begin{tabular}{@{}lccc@{}}
\toprule
Method
& $C_{\mathrm{all}}$ (\%)$\uparrow$
& $C_{\mathrm{occ}}$ (\%)$\uparrow$
& $T_{90}$ (s)$\downarrow$ \\
\midrule

\multicolumn{4}{@{}l}{\textit{Office}} \\
WG-NBVP
& $79.64 \pm 17.87$
& $58.35 \pm 20.67$
& $277.02 \pm 74.34^{\dagger}$ \\

Ours-D
& $96.88 \pm 0.03$
& $99.40 \pm 0.53$
& $151.69 \pm 63.70$ \\

WG-NBVP+L
& $95.52 \pm 0.47$
& $70.80 \pm 3.42$
& $127.08 \pm 35.09$ \\

Ours
& $\mathbf{97.14 \pm 0.11}$
& $\mathbf{99.68 \pm 0.68}$
& $\mathbf{59.05 \pm 8.13}$ \\

\midrule
\multicolumn{4}{@{}l}{\textit{Boardroom}} \\

WG-NBVP
& $87.41 \pm 4.41$
& $80.91 \pm 6.69$
& $436.41^{\ddagger}$ \\

Ours-D
& $99.61 \pm 0.06$
& $99.87 \pm 0.21$
& $149.06 \pm 39.02$ \\

WG-NBVP+L
& $99.17 \pm 0.28$
& $94.75 \pm 2.47$
& $133.61 \pm 11.91$ \\

Ours
& $\mathbf{99.79 \pm 0.02}$
& $\mathbf{99.96 \pm 0.07}$
& $\mathbf{49.46 \pm 26.83}$ \\

\bottomrule
\end{tabular}%
}

\vspace{1mm}
\parbox{\columnwidth}{\footnotesize
$^\dagger$ Only 2/5 runs reached 90\% coverage.
$^\ddagger$ Only 1/5 runs reached 90\% coverage.
}
\end{table}

\begin{figure*}[!t]
    \centering
    \paperfigure[width=0.95\textwidth]{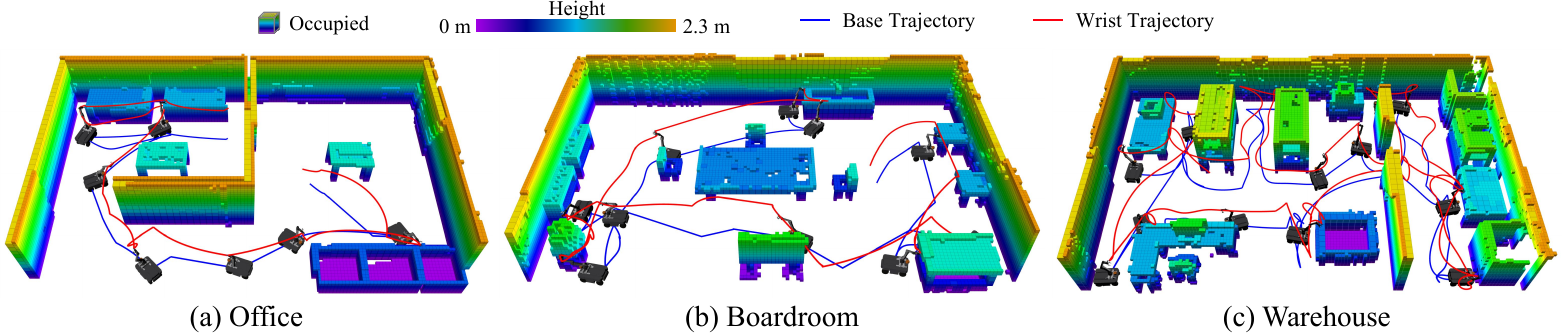}
    \caption{Reconstructed occupancy maps and trajectories from representative exploration runs in (a) Office, (b) Boardroom, and (c) Warehouse. Robot configurations at different exploration stages illustrate coordinated base and wrist motion for observing occluded regions.}
    \label{fig:octomap_result}
\end{figure*}

\begin{figure*}[!t]
\centering
\paperfigure[width=0.95\textwidth]{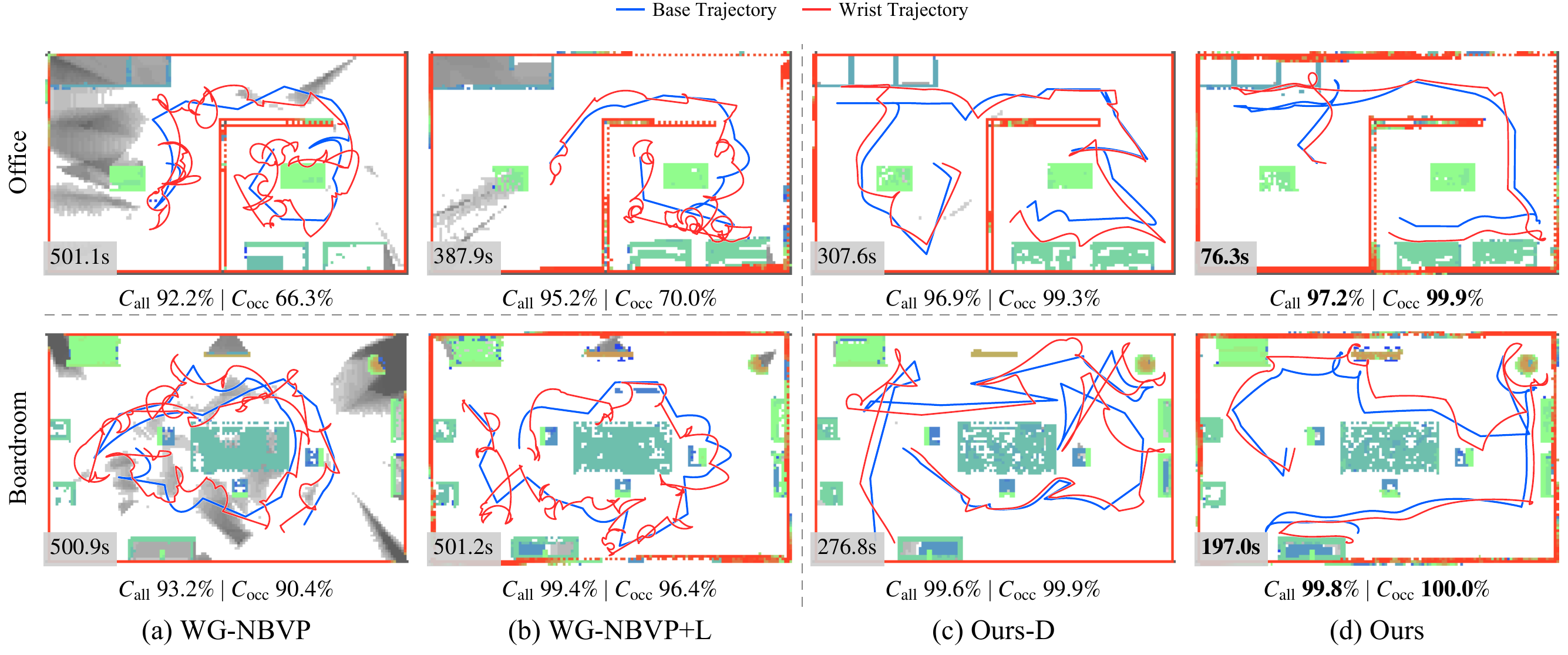}
\caption{Spatial coverage and exploration trajectories.
Representative runs in Office (top) and Boardroom (bottom) compare
residual unknown space and base--wrist motion under a 500~s exploration budget.
Gray encodes the final column-wise unknown fraction of evaluation voxels
($\gamma=0.30$ display transform); occupied voxels are colored by height.
Bold values indicate the best result for each metric in each environment.}
\label{fig:trajectory_comparison}
\end{figure*}

\begin{figure}[!t]
    \centering
    \paperfigure[width=\columnwidth]
    {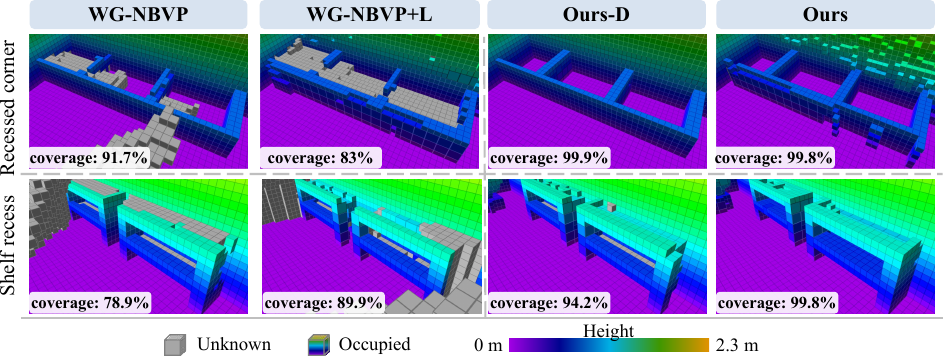}
    \caption{Reconstructed occupancy maps of the
    recessed corner (top) and shelf recess (bottom).}
    \label{fig:roi_qualitative}
\end{figure}

\section{Experiments}
\label{sec:experiments}
\subsection{Experimental Setup and Metrics}
\label{subsec:setup}
The experimental platform is built on an AgileX 
RANGER MINI 3.0 mobile base, equipped with a 
Galaxea A1 robotic arm, a chassis-mounted 
Livox Mid-360 LiDAR, and an Intel RealSense 
D435i wrist-mounted camera.
Comparative experiments in Gazebo Classic use 
an Office with connected rooms and a more open 
Boardroom centered on a conference table, both 
containing occluded and limited-visibility regions.
A more heavily occluded Warehouse supports 
component ablations, while physical 
experiments provide real-world validation.
Fig.~\ref{fig:simulation_environments} shows
the experimental environments and robot platform,
while Fig.~\ref{fig:octomap_result} presents
representative exploration results.
Computations run on an Intel Core Ultra 7
255HX CPU and an NVIDIA GeForce RTX 5060
Laptop GPU.

All methods share a mapping module that 
integrates sensor measurements into 
an OctoMap with 0.1 m resolution, together with
a MINCO-based whole-body planner. Planar-axis
velocity and acceleration limits are
0.7~m/s and 0.7~m/s$^2$, respectively, with
a yaw-rate limit of 1.2~rad/s and an arm-joint
velocity limit of 1.57~rad/s.
An offline ground-truth map defines the evaluation
region $\Omega_{\mathrm{eval}}=
\Omega_{\mathrm{bound}}\cap\Omega_{\mathrm{GT}}$,
excluding unobservable voxels inside solid furniture or walls.
Occlusion-sensitive regions within
$\Omega_{\mathrm{eval}}$ are annotated as
$\Omega_{\mathrm{occ}}$.
For observed voxels $\Omega_{\mathrm{known}}(t)$,
overall and occlusion-region coverage are
\begin{equation}
\begin{aligned}
C_{\mathrm{all}}(t)&=
\frac{|\Omega_{\mathrm{known}}(t)\cap\Omega_{\mathrm{eval}}|}
{|\Omega_{\mathrm{eval}}|},\\
C_{\mathrm{occ}}(t)&=
\frac{|\Omega_{\mathrm{known}}(t)\cap\Omega_{\mathrm{occ}}|}
{|\Omega_{\mathrm{occ}}|}.
\end{aligned}
\label{eq:coverage_metrics}
\end{equation}
We also report time to 90\% overall coverage
($T_{90}$), exploration duration ($T_{\mathrm{exp}}$),
base travel ($L_b$), and total absolute arm
joint travel ($C_a$). Comparisons within each
scene share the starting configuration, and 
a 500~s time budget.
Runs terminate when no executable frontiers remain
or the time budget is exhausted.
Each method is evaluated over five runs.
Results are reported as mean $\pm$ SD,
with exceptions indicated in the tables.

\subsection{Exploration Performance}
\label{subsec:benchmark}
We compare EnRoute3D with WG-NBVP~\cite{9695293}.
WG-NBVP and Ours-D use only the wrist RGB-D camera,
whereas WG-NBVP+L and Ours also use the chassis LiDAR.

\begin{figure}[t]
    \centering
    \paperfigure[width=\linewidth]{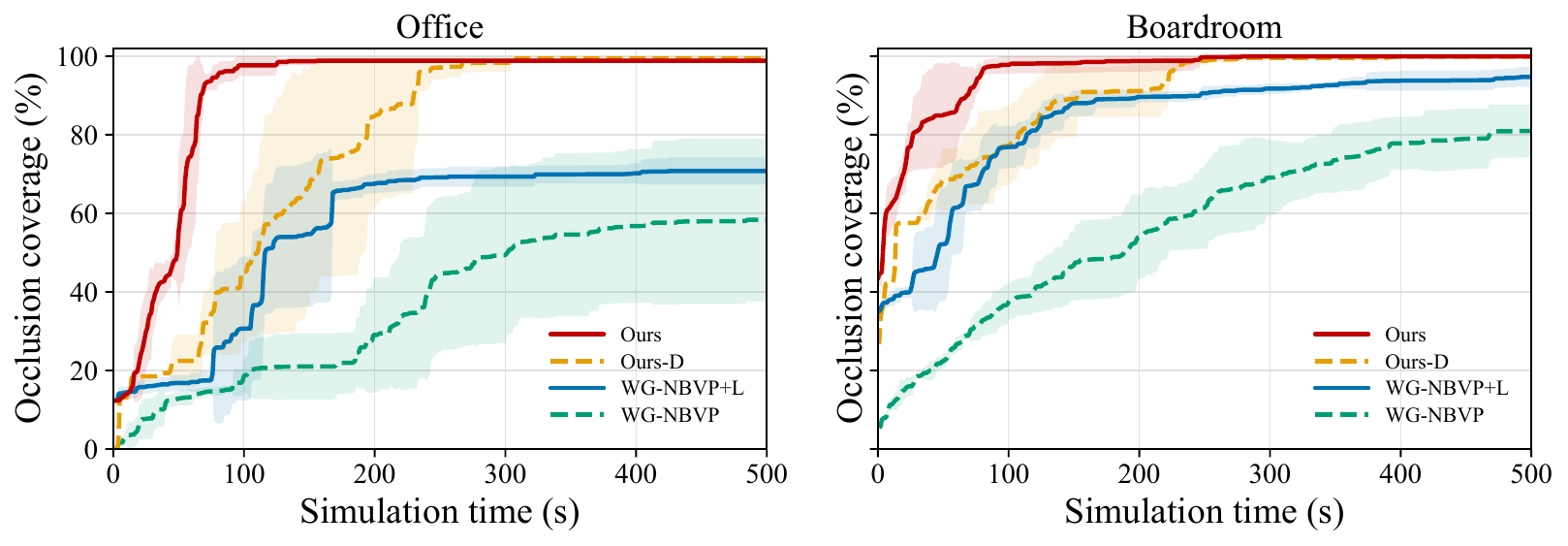}
    \caption{Occlusion coverage versus simulation time in Office and Boardroom.}
    \label{fig:exploration_progress}
\end{figure}

\noindent\textbf{Coverage and exploration speed.}
Under matched sensor configurations,
Ours achieves nearly complete occlusion
coverage in both scenes, with a gain of over
28 percentage points over WG-NBVP+L in Office
(Table~\ref{tab:benchmark}).
Mean $T_{90}$ decreases by 53.5\% in Office
and 63.0\% in Boardroom.
Fig.~\ref{fig:exploration_progress}
illustrates the faster growth
and higher final occlusion coverage of Ours.
The coverage advantage persists with
the wrist RGB-D camera alone:
Ours-D achieves nearly complete occlusion
coverage in all runs across both scenes,
while WG-NBVP reaches 90\% overall coverage
within 500~s in only 2/5 Office runs
and 1/5 Boardroom runs.
These results demonstrate
effective exploration of occluded regions
alongside efficient global exploration
across both sensor configurations.

\noindent\textbf{Spatial reconstruction.}
Fig.~\ref{fig:trajectory_comparison} shows
that Ours follows more direct base paths
with fewer local loops in the wrist
trajectories than the baselines, while
leaving fewer unknown regions.
The recessed corner and shelf recess
in Fig.~\ref{fig:roi_qualitative} further
highlight this advantage: Ours achieves
more complete reconstruction than WG-NBVP+L
in regions with limited visibility.

\begin{figure}[t]
    \centering
    \paperfigure[width=0.98\linewidth]{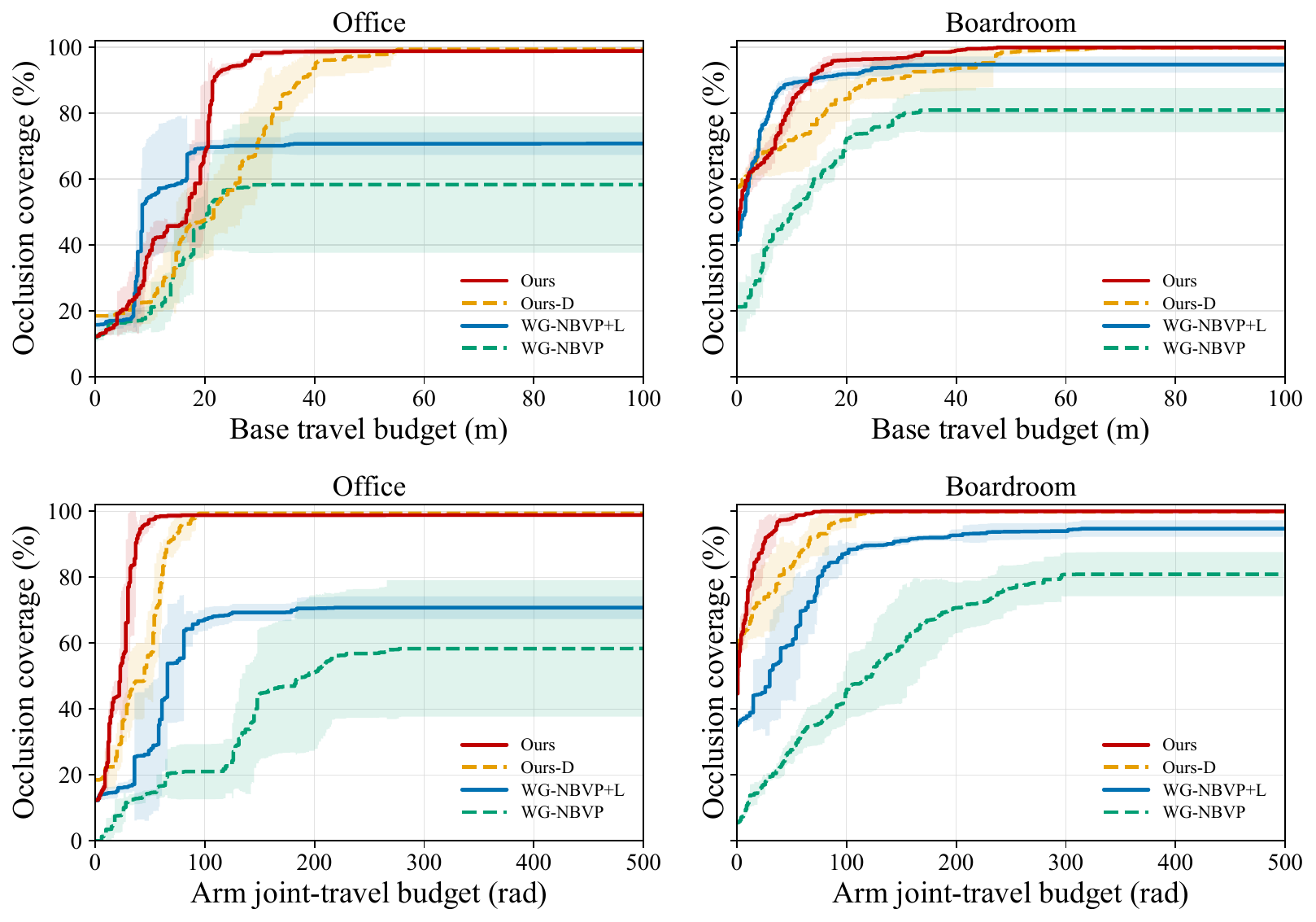}
    \caption{Occlusion coverage versus base travel (top) and arm joint travel (bottom) in Office and Boardroom.}
    \label{fig:occlusion_motion_budget}
\end{figure}

\noindent\textbf{Coverage under motion budgets.}
Fig.~\ref{fig:occlusion_motion_budget} shows
that WG-NBVP+L initially increases coverage with little
base motion but plateaus near 70\% in Office
and 95\% in Boardroom, suggesting limited
use of the arm's potential to observe
blind spots.
Both Ours and Ours-D achieve nearly complete
occlusion coverage, with Ours requiring
less arm joint travel to reach the same
coverage level.
These results show that our method
effectively coordinates base and arm motion
to explore blind spots more thoroughly.

\subsection{Ablation Study}
\label{subsec:ablation}
We evaluate the contributions of active
viewpoint generation, planned wrist observations
during Base tasks, and the continuous observation window
(Table~\ref{tab:ablation_results}).

\begin{table*}[t]
\centering
\caption{Ablation results in Office and Warehouse
(mean $\pm$ SD; best means in bold).}
\label{tab:ablation_results}

\setlength{\tabcolsep}{2.9pt}
\renewcommand{\arraystretch}{1.08}

\begin{tabular}{llccccc}
\toprule

\multirow{2}{*}{Scene}
& \multirow{2}{*}{Method}
& \multicolumn{2}{c}{Exploration Coverage}
& Exploration Efficiency
& \multicolumn{2}{c}{Motion Cost} \\

\cmidrule(lr){3-4}
\cmidrule(lr){5-5}
\cmidrule(lr){6-7}

& &
$C_{\mathrm{all}}$ (\%)$\uparrow$
& $C_{\mathrm{occ}}$ (\%)$\uparrow$
& $T_{\mathrm{exp}}$ (s)$\downarrow$
& $L_b$ (m)$\downarrow$
& $C_a$ (rad)$\downarrow$ \\

\midrule

\multirow{4}{*}{Office}
& w/o Active View Gen.
& $96.87 \pm 0.05$
& $97.56 \pm 0.74$
& $208.77 \pm 67.09$
& $42.14 \pm 7.15$
& $64.89 \pm 14.69$ \\

& w/o Base Wrist Obs.
& $97.00 \pm 0.08$
& $98.88 \pm 0.28$
& $241.94 \pm 145.43$
& $48.34 \pm 12.72$
& $114.05 \pm 25.73$ \\

& w/o Obs. Window
& $96.99 \pm 0.04$
& $99.67 \pm 0.71$
& $135.95 \pm 24.16$
& $41.17 \pm 4.05$
& $\mathbf{49.82 \pm 10.31}$ \\

& Ours
& $\mathbf{97.14 \pm 0.11}$
& $\mathbf{99.68 \pm 0.68}$
& $\mathbf{118.81 \pm 36.77}$
& $\mathbf{35.77 \pm 6.11}$
& $64.49 \pm 18.13$ \\

\midrule

\multirow{4}{*}{Warehouse}
& w/o Active View Gen.
& $92.60 \pm 8.96$
& $76.38 \pm 9.38$
& $>500^{\dagger}$
& --
& -- \\

& w/o Base Wrist Obs.
& $95.87 \pm 3.79$
& $82.90 \pm 4.78$
& $376.11 \pm 140.39^{\ddagger}$
& $68.04 \pm 3.33^{\ddagger}$
& $175.72 \pm 64.84^{\ddagger}$ \\

& w/o Obs. Window
& $97.56 \pm 0.15$
& $84.96 \pm 0.63$
& $347.89 \pm 101.40$
& $\mathbf{64.77 \pm 11.79}$
& $\mathbf{107.99 \pm 30.42}$ \\

& Ours
& $\mathbf{97.61 \pm 0.21}$
& $\mathbf{85.20 \pm 0.48}$
& $\mathbf{323.86 \pm 78.64}$
& $81.95 \pm 17.13$
& $149.99 \pm 26.12$ \\

\bottomrule
\end{tabular}

\vspace{1mm}
\begin{minipage}{0.96\textwidth}
\footnotesize
$^{\dagger}$ 0/5 runs completed exploration within 500~s.
$^{\ddagger}$ 3/5 runs completed exploration within 500~s;
marked statistics include completed runs only.
\end{minipage}
\end{table*}

\begin{table}[!t]
    \centering
    \caption{Effect of active viewpoint generation on IK feasibility.}
    \label{tab:ablation_active_view}
    \small
    \setlength{\tabcolsep}{10pt}
    \begin{tabular}{@{}lcc@{}}
        \toprule
        Method & Office (\%) & Warehouse (\%) \\
        \midrule
        w/o Active View Gen.
        & $62.88 \pm 8.97$
        & $38.06 \pm 24.24$ \\
        Ours
        & $\mathbf{98.00 \pm 4.47}$
        & $\mathbf{77.50 \pm 7.59}$ \\
        \bottomrule
    \end{tabular}

    \vspace{2pt}
    \begin{minipage}{\linewidth}
        \footnotesize
        \textit{Note:} Percentage of tasks admitting
        at least one feasible IK solution
        (mean $\pm$ SD).
    \end{minipage}
\end{table}

\begin{figure}[t]
    \centering
    \paperfigure[width=\columnwidth]{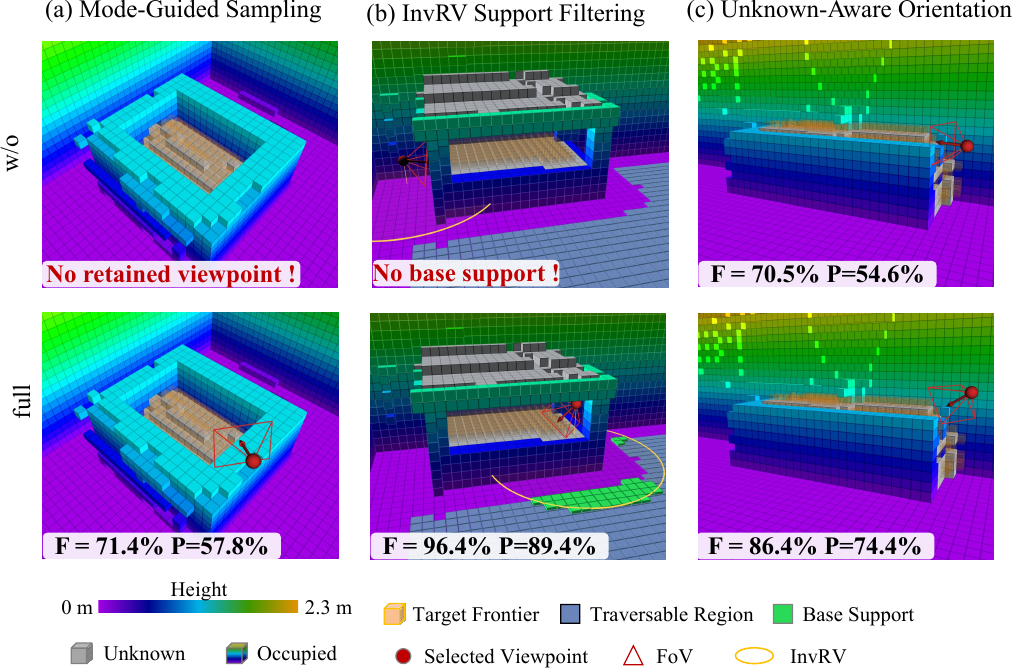}
    \caption{Viewpoint-generation ablations. Top/bottom: component disabled/enabled. $F$/$P$ denote visible frontier/unknown-probe fractions.}
    \label{fig:viewpoint_generation_comparison}
\end{figure}

\noindent\textbf{Active viewpoint generation.}
The ablation uses ring sampling for both modes,
omits InvRV support filtering, and optimizes
viewing orientation using frontier visibility alone.
Active viewpoint generation increases the
proportion of tasks with at least one feasible
IK solution from 62.88\% to 98.00\% in Office
and from 38.06\% to 77.50\% in Warehouse
(Table~\ref{tab:ablation_active_view}).
Without this component, none of the five
Warehouse runs completes exploration within
500~s, consistent with the lower IK feasibility.
The component also improves occlusion
coverage in both scenes and reduces mean
exploration time in Office
(Table~\ref{tab:ablation_results}).
The lower occlusion coverage in Warehouse
partly reflects tall structures extending
beyond the configured exploration height range.
Fig.~\ref{fig:viewpoint_generation_comparison}
visually illustrates the effects of
mode-guided sampling, geometric support
filtering, and unknown-aware orientation
through individual component ablations.

\noindent\textbf{Wrist observations during Base tasks.}
To assess the contribution of planned wrist
observations, we plan LiDAR target viewpoints
instead of active wrist camera viewpoints
during Base tasks. Arm tasks retain wrist
RGB-D sensing, and both sensor streams
are still fused for mapping.
With planned wrist observations, mean
exploration time and arm joint travel
are lower in Office, while occlusion
coverage improves in both scenes
(Table~\ref{tab:ablation_results}).
These results suggest that coordinating
base motion and wrist sensing can improve
both global exploration efficiency and
coverage of locally occluded regions.

\begin{table}[!t]
    \centering
    \caption{Effect of the continuous observation window on planning rounds and coverage gains per plan.}
    \label{tab:ablation_comp_view}
    \small
    \setlength{\tabcolsep}{5pt}

    \resizebox{\linewidth}{!}{%
    \begin{tabular}{@{}llccc@{}}
        \toprule
        Scene & Method
        & \shortstack{Planning\\rounds $\downarrow$}
        & \shortstack{Mean $\Delta C_{\mathrm{all}}$/plan\\(pp) $\uparrow$}
        & \shortstack{Mean $\Delta C_{\mathrm{occ}}$/plan\\(pp) $\uparrow$} \\
        \midrule
        \multirow{2}{*}{Office}
        & w/o Obs. Window
        & $19.00 \pm 2.45$
        & $2.93 \pm 0.36$
        & $4.97 \pm 0.60$ \\
        & Ours
        & $\mathbf{17.60 \pm 2.30}$
        & $\mathbf{3.04 \pm 0.38}$
        & $\mathbf{5.09 \pm 0.68}$ \\
        \midrule
        \multirow{2}{*}{Warehouse}
        & w/o Obs. Window
        & $29.80 \pm 4.92$
        & $2.62 \pm 0.32$
        & $2.06 \pm 0.24$ \\
        & Ours
        & $\mathbf{22.20 \pm 3.11}$
        & $\mathbf{3.34 \pm 0.57}$
        & $\mathbf{2.65 \pm 0.45}$ \\
        \bottomrule
    \end{tabular}%
    }
    \vspace{2pt}
    \begin{minipage}{\linewidth}
        \footnotesize
        \textit{Note:} Planning rounds are counted per run;
        coverage gains are measured per successful
        plan in percentage points.
        Mean $\pm$ sample SD.
    \end{minipage}
    \vspace{2pt}
\end{table}

\noindent\textbf{Continuous observation window.}
Compared with using only a single view, complementary views increase coverage per successful local plan
and reduce planning rounds, particularly in Warehouse
(Table~\ref{tab:ablation_comp_view}).
Fig.~\ref{fig:complementary_window_process}
illustrates how observations along the
planned A-to-P whole-body trajectory
progressively reveal occluded space.
With similar final coverage, lower mean
exploration times in both scenes suggest
improved exploration efficiency
(Table~\ref{tab:ablation_results}).
The accompanying increase in motion cost
may result from additional pose adjustments for complementary observations.
These results suggest that the observation window improves coverage per plan and exploration efficiency.

\subsection{Real-World Demonstration}
\label{subsec:real_world}
\begin{figure}[!t]
    \centering
    \paperfigure[width=0.90\columnwidth]
    {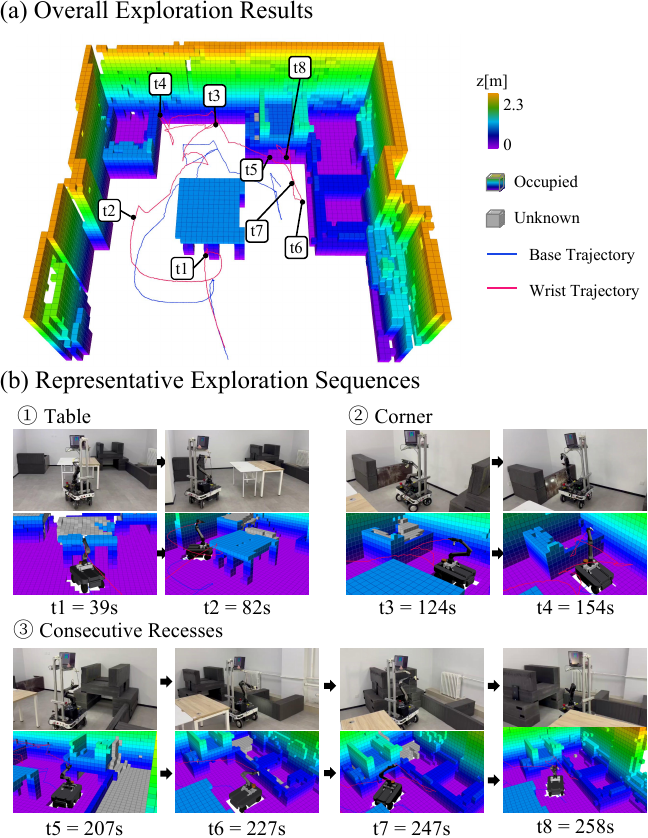}
    \caption{Real-world exploration: (a) occupancy map and trajectories; (b) observation sequences and map updates in three representative scenarios.}
    \label{fig:real_world_exploration}
\end{figure}
Fig.~\ref{fig:real_world_exploration} presents the reconstructed occupancy map,
base and wrist trajectories, and representative
observations in three occluded indoor regions.
The robot actively repositions its wrist camera
while navigating around furniture to observe
recessed and partially occluded spaces.
The effective exploration duration was 261~s,
with an estimated base travel of 15.93~m and
total arm joint travel of 107.77~rad.
Final voxel coverage within the exploration region
reached 91.08\%.
These results demonstrate the physical
deployment of the integrated exploration
framework.

\section{Conclusions}
\label{sec:conclusions}
This work presented EnRoute3D, a route-guided hierarchical framework combining active perception tasks and continuous observation windows for blind-spot exploration. Sensor-matched simulations show improved exploration efficiency and occluded-space coverage, while real-world experiments validate practical execution. Ablations highlight the benefits of active viewpoint generation and the coverage–motion trade-off of complementary observations. The current framework addresses geometric coverage with a single mobile manipulator. Future work will incorporate semantic guidance and extend the framework to cooperative multi-robot target search in larger, more complex multi-floor environments.

\bibliographystyle{IEEEtran}
\bibliography{IEEEabrv,references}

\end{document}